\documentclass{article}

\usepackage{microtype}
\usepackage{graphicx}
\usepackage{subcaption}
\usepackage{booktabs}
\usepackage{xcolor}
\usepackage{hyperref}

\usepackage[preprint]{icml2026}
\usepackage{amsmath}
\usepackage{amssymb}
\usepackage{mathtools}
\usepackage{amsthm}
\usepackage[capitalize,noabbrev]{cleveref}
\crefname{appendix}{Appendix}{Appendices}

\theoremstyle{plain}
\newtheorem{proposition}{Proposition}

\newcommand{\cnone}{\textsc{none}}
\newcommand{\crep}{\textsc{replace}}
\newcommand{\cmask}{\textsc{mask}}
\newcommand{\cmark}{\textsc{replace+mark}}
\newcommand{\cuni}{\textsc{replace-uni}}
\newcommand{\cunimark}{\textsc{replace-uni+mark}}

\icmltitlerunning{Random-Token Replacement Shifts Grammatical Errors Toward Frequent Words}

\begin{document}

\twocolumn[
  \icmltitle{Random-Token Replacement Shifts Grammatical Errors\\
    Toward Frequent Words}

  \begin{icmlauthorlist}
    \icmlauthor{Wonsup Shin}{aff1}
    \icmlauthor{Jingu Kim}{aff1}
  \end{icmlauthorlist}
  \icmlaffiliation{aff1}{Flitto, Seoul, Republic of Korea}
  \icmlcorrespondingauthor{Wonsup Shin}{wonsup.shin@flitto.com}
  \icmlkeywords{input corruption, data augmentation, language models, BLiMP}

  \vskip 0.3in
]

\printAffiliationsAndNotice{}

\begin{abstract}
Random-token replacement and masking are input-corruption augmentations for pretraining autoregressive language models.
Each lowers validation loss when the training data is heavily repeated.
We show that replacement, unlike masking, shifts the grammatical errors of the model toward frequent words. Most of this shift arises because the model cannot see which tokens were replaced.
We train models of 97M, 287M and 935M parameters on BabyLM Strict-Small, a 10M-word corpus, for 22 epochs.
We test them on BLiMP minimal pairs.
With a constant learning rate, replacement and masking lower final validation loss by similar amounts, but only replacement decreases BLiMP accuracy, by 1.9 to 2.9 points.
On pairs in which word frequency alone favors the ungrammatical sentence, replacement decreases accuracy by 6.8 to 9.1 points, while on the other pairs it increases accuracy by 1.4 to 3.3 points.
The shift is not limited to heavily repeated data.
It appears after about 2 epochs, also on a 10 times larger corpus on which no corruption lowers validation loss.
We further show that a trainable corruption marker at each corrupted position removes most of the shift, while the same marker at random positions does not.
A Bayes-optimal analysis predicts the direction of the shift.
When corrupted positions are invisible to the model, the loss-minimizing predictor gives less weight to tokens that are unlikely in their context.
As the corruption rate approaches one, this predictor comes to score a whole sentence by word frequency alone, and in trained models the shift of replacement grows with the corruption rate.
When input corruption inserts random tokens, the corrupted positions should be visible to the model.
\end{abstract}

\section{Introduction}
\label{sec:intro}

\begin{figure}[t]
\centering
\includegraphics[width=\linewidth]{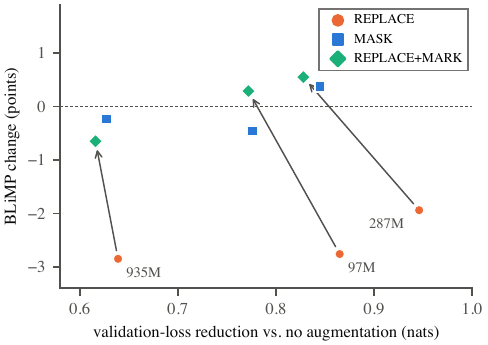}
\caption{\textbf{Validation-loss reduction against BLiMP change}, each relative to no augmentation, final checkpoint, mean of three seeds. Each arrow goes from replacement to marked replacement at the same model size. The two conditions insert the same tokens and differ only in the corruption marker, a trainable vector added at each corrupted position.}
\label{fig:summary}
\end{figure}

Input-corruption augmentation is an old tool in language-model pretraining.
BERT corrupts 15\% of input tokens and replaces most of them with a mask token, some with random tokens and some with themselves \citep{devlin2019bert}.
The stated reason for the random tokens is to reduce the mismatch with fine-tuning, where the mask token never appears.
Later models kept this mix \citep{liu2019roberta,joshi2020spanbert,he2021deberta}.
When \citet{wettig2023mask} tested the mix, the random tokens slightly lowered most downstream scores.

Autoregressive language models are now often trained on repeated data \citep{muennighoff2023scaling}, and the same corruptions are used there as regularizers \citep{chen2026augmentation}.
\citet{chen2026augmentation} compare them by validation loss and report that random-token replacement lowers it more than masking.
\citet{shin2026replacement} find that replacement lowers the final validation loss on nine of ten repeated corpora, from Korean and Japanese web text to code.
Yet two models with the same loss can behave differently \citep{liu2023samepretraining}.
To our knowledge, no prior work tests whether the kind of corruption changes the grammatical judgments of a model.

We run such a test on small language models trained on BabyLM Strict-Small at three sizes, with BLiMP as the main grammatical benchmark.
\Cref{fig:summary} summarizes the answer.
At the end of training with a constant learning rate, masking lowers validation loss 89\% to 98\% as much as replacement, but only replacement decreases BLiMP accuracy, by 1.9 to 2.9 points.
The decrease is not spread evenly over the minimal pairs.
On pairs where the ungrammatical sentence is more likely by word frequency alone, replacement decreases accuracy by 6.8 to 9.1 points, while on the other pairs it increases accuracy by 1.4 to 3.3 points.
Replacement thus shifts the errors of the model toward frequent words.
Against no augmentation at the same step, the shift is present from the first saved checkpoint, about 2 epochs into training. It also holds at corruption rates of 5\% and 30\% and with a decaying learning rate.
The shift also appears on BabyLM Strict, a 100M-word corpus on which training covers about 2 epochs.
On BabyLM Strict, no corruption lowers validation loss, yet replacement decreases BLiMP accuracy by 3.2 to 4.9 points and shifts its errors toward frequent words.

Replacement and masking differ in two ways.
They insert different tokens, and only masking lets the model see which positions were corrupted.
Keeping the same random tokens but marking the corrupted positions removes most of the shift.
Drawing the random tokens from the unigram distribution keeps the shift, and marking these unigram tokens removes it again.
The shift therefore depends on whether the model can see which positions were corrupted.
A Bayes-optimal analysis explains why invisible corruption weakens the input evidence, and a decomposition of sentence probabilities links this weaker evidence to the shift.

This paper makes three contributions.
\begin{itemize}
  \item We show that random-token replacement and masking lower validation loss by similar amounts, but replacement shifts BLiMP errors toward frequent words much more (\cref{sec:phenomenon}).
  \item We trace the shift to the visibility of corrupted positions with controls that change one factor each (\cref{sec:visibility}), and predict the direction of the shift with a Bayes-optimal analysis whose direction trained models follow (\cref{sec:theory}).
  \item We measure how large the random fraction of a mixed corruption can be before the shift appears, and find that the largest tolerable fraction we tested is 1\% at 287M and 5\% at 97M (\cref{sec:fraction}).
\end{itemize}
When input corruption inserts random tokens into the training data of an autoregressive language model, the corrupted positions should be visible to the model.

\section{Setup}
\label{sec:setup}

\paragraph{Input corruption.}
We train decoder-only language models with next-token prediction.
Input-corruption augmentation changes the input sequence and keeps the prediction targets unchanged.
At every training step, each input position is corrupted independently with probability $p=0.15$, the \emph{corruption rate}.
The original input token $x_t$ at position $t$ is corrupted into a token $z_t$.
The target at every position is still the original next token $x_{t+1}$.
The conditions below differ only in how $z_t$ is chosen and in whether the model can see which positions were corrupted.
We call this second property the \emph{visibility} of corrupted positions.
\begin{itemize}
  \item \textbf{No augmentation} (\cnone) uses $p=0$.
  \item \textbf{Random-token replacement} (\crep) draws $z_t$ uniformly from the 16,000-token vocabulary.
        A corrupted token looks like any other token, so corruption is invisible.
  \item \textbf{Masking} (\cmask) sets $z_t$ to a special mask token that never occurs in the training or evaluation data, so corruption is visible.
  \item \textbf{Marked replacement} (\cmark) draws $z_t$ as \crep{} does and adds a trainable vector, the \emph{corruption marker}, to the input embedding at corrupted positions.
        The input tokens are the same as in \crep{}, and corruption is visible.
  \item \textbf{Unigram replacement} (\cuni) draws $z_t$ from the unigram distribution $\pi$ of the training data.
        Corruption stays invisible, and only the distribution of $z_t$ changes.
  \item \textbf{Marked unigram replacement} (\cunimark) draws $z_t$ as \cuni{} does and adds the corruption marker.
  \item \textbf{Mixed corruption} applies \crep{} with probability $s$ and \cmask{} with probability $1-s$ at each corrupted position.
        We call $s$ the \emph{random fraction}.
        \cmask{} is $s=0$ and \crep{} is $s=1$.
\end{itemize}
For a given seed, all conditions corrupt the same positions.
\crep{}, \cmark{} and mixed corruption also draw the same random tokens.
A difference between two of these conditions therefore comes only from how they fill and mark the corrupted positions.

\paragraph{Data and models.}
We train on BabyLM Strict-Small, a corpus of 10M English words \citep{babylm2026cfp}.
A SentencePiece tokenizer \citep{kudo2018sentencepiece} with 16,000 tokens, trained on the training split, gives 15.3M training tokens and 0.76M validation tokens.
The models are decoder-only Transformers \citep{vaswani2017attention} with 97M, 287M and 935M parameters.
Each model trains for 20,700 steps with batches of 8 sequences of 2,048 tokens.
This is 339M tokens, so the model sees each training token about 22 times.
The learning rate is $6\times10^{-4}$, $3\times10^{-4}$ and $2.5\times10^{-4}$ for the three sizes, following GPT-3 and Pythia models of similar size \citep{brown2020gpt3,biderman2023pythia}, and is constant after 300 warmup steps.
Every condition runs with three seeds.
We compare two conditions only between runs with the same seed and call each such comparison a \emph{seed pair}.
At 97M and 287M we also train \cnone{}, \crep{}, \cmask{} and \cmark{} with a cosine schedule that decays the learning rate to one tenth of its peak.
At 97M we further train \crep{}, \cmask{} and \cmark{} with corruption rates $p=0.05$ and $p=0.30$.
At each size we also train \cnone{}, \crep{}, \cmask{} and \cmark{} on BabyLM Strict, the 100M-word version of the corpus, with the same tokenizer and the same 20,700 steps, which is about 2.2 epochs.
\Cref{app:recipe} lists the full configuration.

\paragraph{Checkpoints and loss.}
We evaluate validation loss every 300 steps.
Unless stated otherwise, we report the \emph{final checkpoint} at step 20,700.
\Cref{sec:phenomenon} also reports two other checkpoints. One is the \emph{minimum-loss checkpoint}, the step with the lowest validation loss. The other is the checkpoint at step 9,000, the last one saved within the BabyLM limit of 10 epochs.
The \emph{loss reduction} of a condition is the final validation loss of \cnone{} minus the final validation loss of the condition, in nats.
A positive loss reduction means the condition lowers validation loss.

\paragraph{Grammatical judgment.}
A minimal pair is a grammatical sentence and an ungrammatical sentence that differ in one place.
A model judges a pair correctly when it assigns the higher probability to the grammatical sentence.
Our main benchmark is BLiMP \citep{warstadt2020blimp}, in the filtered version of the BabyLM evaluation pipeline, which has 59,875 pairs in 67 paradigms.
Each paradigm is a set of pairs that test one grammatical contrast, such as subject-verb agreement.
The score is the mean accuracy over paradigms, in percent, and we give differences between scores in points.
We repeat the main comparisons on two more benchmarks, Zorro and FreqBLiMP.
Zorro has 23 paradigms with 2,000 pairs each and uses only frequent words \citep{huebner2021babyberta}.
FreqBLiMP rebuilds the BLiMP paradigms with frequent words and with rare words, 67,000 pairs each \citep{white2026freqblimp}.
All scores come from the official BabyLM zero-shot pipeline.
Analyses over training steps use the reduced set of 13,400 BLiMP pairs that the pipeline scores at every saved checkpoint, so their values differ slightly from those on the full set, \cref{app:budget}.

\paragraph{Frequency interaction.}
Sentence probability in a minimal pair mixes grammar with word frequency \citep{lau2017grammaticality}.
To see whether a decrease in BLiMP accuracy follows word frequency, we score each sentence by its unigram log-probability, the sum of $\log\pi$ over its tokens.
Here $\pi$ is the unigram distribution of the 16,000 SentencePiece tokens, so word frequency in this paper means the frequency of these tokens.
A pair is \emph{frequency-adverse} when the ungrammatical sentence has the higher unigram log-probability, and \emph{frequency-favorable} when the grammatical sentence does.
We drop pairs with equal scores, which leaves 51,627 BLiMP pairs, 45\% of them frequency-adverse.
For two conditions $A$ and $B$, let $\Delta_i$ be the accuracy of $A$ minus the accuracy of $B$ on pair $i$, averaged over the three seeds.
The \emph{frequency interaction} is
\begin{equation}
  I(A,B) = \operatorname{mean}_{i\in\mathcal{F}^-}\Delta_i - \operatorname{mean}_{i\in\mathcal{F}^+}\Delta_i ,
  \label{eq:interaction}
\end{equation}
where $\mathcal{F}^-$ and $\mathcal{F}^+$ are the frequency-adverse and frequency-favorable pairs.
We report $I$ in points with a 95\% bootstrap interval over pairs.
When we do not name $B$, it is \cnone{}.
A negative $I(A,B)$ means that $A$ decreases accuracy more than $B$ on frequency-adverse pairs, and we then say that the errors of $A$ \emph{shift} toward frequent words relative to $B$.

\section{Replacement Shifts BLiMP Errors Toward Frequent Words}
\label{sec:phenomenon}

\begin{table}[t]
\caption{\textbf{Final-checkpoint results, mean of three seeds.} Reduction is the loss reduction of \cref{sec:setup}. BLiMP is the score in percent. $I$ is the frequency interaction against \cnone{} in points, \cref{eq:interaction}.}
\label{tab:main}
\centering
\small
\setlength{\tabcolsep}{4pt}
\begin{tabular}{llrrr}
\toprule
Size & Condition & Reduction & BLiMP & $I$ \\
\midrule
97M  & \cnone{} & -- & 65.56 & -- \\
     & \crep{}  & 0.865 & 62.81 & $-8.1$ \\
     & \cmask{} & 0.776 & 65.10 & $-2.1$ \\
     & \cmark{} & 0.772 & 65.86 & $-0.4$ \\
     & \cuni{}  & 0.987 & 64.35 & $-6.7$ \\
     & \cunimark{} & 0.769 & 65.19 & $-1.2$ \\
\midrule
287M & \cnone{} & -- & 64.39 & -- \\
     & \crep{}  & 0.946 & 62.45 & $-10.9$ \\
     & \cmask{} & 0.845 & 64.76 & $-1.5$ \\
     & \cmark{} & 0.828 & 64.95 & $-2.4$ \\
     & \cuni{}  & 1.178 & 62.90 & $-10.4$ \\
     & \cunimark{} & 0.843 & 65.08 & $-3.2$ \\
\midrule
935M & \cnone{} & -- & 64.13 & -- \\
     & \crep{}  & 0.639 & 61.28 & $-11.3$ \\
     & \cmask{} & 0.627 & 63.90 & $-3.3$ \\
     & \cmark{} & 0.616 & 63.48 & $-3.5$ \\
     & \cuni{}  & 0.838 & 61.57 & $-8.6$ \\
     & \cunimark{} & 0.635 & 63.56 & $-1.8$ \\
\bottomrule
\end{tabular}
\end{table}

\paragraph{The loss reductions are similar, but the BLiMP scores are not.}
Replacement and masking lower the final validation loss by similar amounts at all three sizes, the Reduction column of \cref{tab:main}.
The loss reduction of masking is 90\%, 89\% and 98\% of that of replacement.
On BLiMP, however, replacement decreases accuracy by 1.9 to 2.9 points at every size, while masking leaves BLiMP close to the score of \cnone{}.
A gap at the final checkpoint could still come from a small difference in loss.
We therefore pair checkpoints of \crep{} and \cmask{} that reach the same validation loss, using the checkpoints saved every 1,800 steps.
At matched loss, replacement is still about 2 points below masking at every size, and the gap is negative for all nine seed pairs, \cref{app:matched}.
At matched validation loss after the minimum of each run, $I(\crep,\cmask)$ is also negative in all nine seed pairs, $-4.8$ to $-9.7$ points, so replacement still decreases accuracy more on frequency-adverse pairs.

\paragraph{The decrease in BLiMP accuracy follows word frequency.}
The frequency interaction of replacement is large and negative at every size, while that of masking is small.
Replacement decreases BLiMP accuracy on frequency-adverse pairs by 6.8, 7.6 and 9.1 points and increases it on frequency-favorable pairs by 1.4, 3.3 and 2.2 points, \cref{app:covariate}.
Frequency-adverse and frequency-favorable pairs also differ in paradigm and in sentence length.
When we compare pairs only within each paradigm and add the length difference as a covariate, the interaction of replacement keeps 64\%, 97\% and 91\% of its size.
The 95\% interval of the controlled interaction stays below zero at every model size.
The interaction of replacement is also not specific to one training run, since it is negative in all nine seed pairs, \cref{tab:seedpairs}.
Finally, we score each pair by SLOR, the syntactic log-odds ratio \citep{lau2017grammaticality}, which subtracts the unigram log-probability of a sentence from its log-probability. SLOR without length normalization keeps the decrease in BLiMP accuracy but not the frequency interaction. Replacement therefore makes sentence probability less sensitive to the input tokens, and word frequency decides which pairs the model judges wrongly. \Cref{sec:theory} measures this change in sentence probability and explains why it follows from invisible corruption.

\begin{figure*}[t]
\centering
\includegraphics[width=\textwidth]{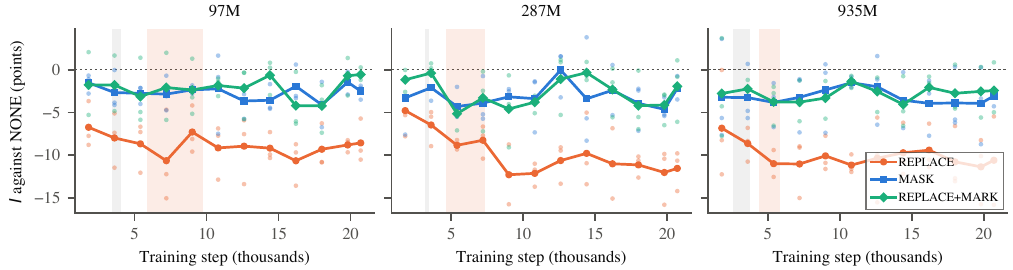}
\caption{\textbf{Frequency interaction against \cnone{} of the same seed at the same step}, over training. Steps are the checkpoints saved every 1,800 steps and the final step, all on the reduced BLiMP set of \cref{app:budget}. Small dots are seeds and lines connect seed means. Shaded bands span the minimum-loss steps of \cnone{} (gray) and \crep{} (orange) over seeds.}
\label{fig:trajectory}
\end{figure*}

\paragraph{Longer training does not create the shift.}
Our models train for 22 epochs, more than the 10 epochs that the BabyLM challenge allows.
At step 9,000, the latest saved checkpoint within that limit, replacement already decreases accuracy at every size, in all nine seed pairs, \cref{tab:robust}.
The frequency interaction of replacement at this step is close to its value at the final checkpoint.

The shift starts even earlier. Against \cnone{} at the same step, replacement has a negative frequency interaction at every saved checkpoint, in every seed at all three sizes, \cref{fig:trajectory}.
At step 1,800, about 2 epochs, its interaction is already $-6.7$, $-4.8$ and $-6.8$ points.
Stopping at the minimum-loss checkpoint is another natural fix.
At that checkpoint, every augmentation lowers validation loss by less than 0.08 nats, and replacement still decreases BLiMP accuracy, although at 287M the change is close to zero, \cref{app:budget}.

\begin{table}[t]
\caption{\textbf{Replacement against \cnone{} at step 9,000 and under other training settings}, mean over three seed pairs, with the number of negative seed pairs for $\Delta$ and Mark in parentheses. $\Delta$ is \crep{} minus \cnone{} and Mark is \cmark{} minus \crep{}, both in BLiMP points.}
\label{tab:robust}
\centering\small\setlength{\tabcolsep}{3.5pt}
\begin{tabular}{llrrr}
\toprule
Setting & Size & $\Delta$ & $I$ & Mark \\
\midrule
Step 9,000 & 97M  & $-1.23$ (3) & $-7.3$  & $+1.94$ (0) \\
           & 287M & $-1.81$ (3) & $-12.3$ & $+1.42$ (0) \\
           & 935M & $-2.40$ (3) & $-10.1$ & $+1.91$ (0) \\
\midrule
$p=0.05$   & 97M & $-2.54$ (3) & $-6.0$  & $+1.77$ (0) \\
$p=0.15$   & 97M & $-2.75$ (3) & $-8.1$  & $+3.05$ (0) \\
$p=0.30$   & 97M & $-2.56$ (3) & $-12.0$ & $+2.28$ (0) \\
Cosine     & 97M & $-0.71$ (2) & $-11.0$ & $+0.49$ (0) \\
Cosine     & 287M & $-0.93$ (3) & $-10.8$ & $+0.96$ (0) \\
\midrule
BabyLM Strict & 97M & $-4.19$ (3) & $-6.7$ & $+2.71$ (0) \\
              & 287M & $-4.85$ (3) & $-5.6$ & $+3.18$ (0) \\
              & 935M & $-3.16$ (3) & $-3.6$ & $+2.66$ (0) \\
\bottomrule
\end{tabular}
\end{table}

\paragraph{The shift holds across training settings and benchmarks.}
At 97M, replacement decreases BLiMP accuracy by about 2.5 points in all three seed pairs at corruption rates 0.05 and 0.30, as at 0.15, \cref{tab:robust}.
Masking stays within 1 point of \cnone{} at rates 0.05 and 0.30, and marked replacement again scores above replacement in every seed pair, \cref{tab:rate}.
With a cosine schedule, replacement decreases BLiMP accuracy by only 0.7 points at 97M and by 0.9 points at 287M, against 2.8 and 1.9 points with a constant learning rate.
The frequency interaction is $-11.0$ and $-10.8$ points, at least as large as with a constant learning rate in \cref{tab:main}.
With a decaying learning rate, replacement thus decreases BLiMP accuracy less, but its errors still shift toward frequent words.

The shift also appears on ten times more data.
Every corruption there raises validation loss at every size, by 0.02 to 0.07 nats over \cnone{}, \cref{tab:strict}.
Replacement still decreases BLiMP accuracy at every size, in all nine seed pairs, and its frequency interaction is $-6.7$, $-5.6$ and $-3.6$ points, \cref{tab:robust}.

We repeat the comparisons of \crep{} with \cmask{} and of \cmark{} with \crep{} on Zorro and FreqBLiMP, \cref{tab:bench}.
On FreqBLiMP, replacement again scores 1.7 to 2.3 points below masking, and the frequency interaction against masking, $I(\crep{},\cmask{})$, is $-7$ to $-11$ points.
On Zorro, replacement also scores below masking at every size, \cref{app:full}.

\paragraph{The shift appears in next-token prediction.}
We evaluate the next-token predictions of the final checkpoints on all 0.76M tokens of the BabyLM validation text.
Where the top prediction is wrong, we measure how much more frequent the predicted token is than the correct one, as the difference in their unigram log-probabilities.
This difference is larger for replacement than for masking by 0.12, 0.12 and 0.13 nats at the three sizes, and larger than for marked replacement by 0.12, 0.13 and 0.14 nats, in all nine seed pairs each.
Marked replacement and masking differ by less than 0.01 nats on average.
On the 47\% of positions where replacement, masking and marked replacement are all wrong, this difference is still larger for replacement than for the other two, so the gap does not come from which positions each model gets wrong, \cref{app:textfreq}.
Compared with masking, the wrong predictions of replacement thus shift toward frequent tokens on the validation text, and marking removes this shift.

\section{Visibility Explains Most of the Shift}
\label{sec:visibility}

Replacement differs from masking in two properties, the visibility of corrupted positions and the tokens it inserts.
We change one property at a time.

\paragraph{Marking the corrupted positions restores most of the BLiMP score.}
Marked replacement inserts the same random tokens as replacement, at the same positions, and only adds the corruption marker.
Adding the corruption marker raises BLiMP by 3.0, 2.5 and 2.2 points over replacement, and the difference is positive for all nine seed pairs.
At 97M and 287M, marked replacement reaches the score of \cnone{}.
At 935M it recovers 2.2 of the 2.9-point decrease from replacement.
Its loss reduction is that of masking, not that of replacement, \cref{tab:main}.

\paragraph{Marking removes most of the frequency interaction.}
The frequency interaction of marked replacement is much smaller than that of replacement at every model size in \cref{tab:main}. At 97M and 935M it is at the level of masking.
The frequency interaction of marked replacement against replacement, $I(\cmark{},\crep{})$, is $+7.7$ points at 97M and, pooled over 287M and 935M, $+8.2$ points with interval $[7.7, 8.6]$.
When we compare pairs only within each paradigm and add the length difference as a covariate, $I(\cmark{},\crep{})$ is still $+4.4$ to $+6.4$ points at every size, with every 95\% interval above zero, \cref{tab:covariate}.

\paragraph{The corruption marker at random positions does not remove the shift.}
The corruption marker might raise BLiMP only because it adds a trainable vector to the input.
We therefore train a condition at 97M with a \emph{placebo marker}, the same marker added at random positions, at the same rate but independent of the corruption.
Tokens are replaced exactly as in \crep{}, so \crep{} with the placebo marker differs from \cmark{} only in the positions where the marker is added.
With the placebo marker, the frequency interaction is $-8.9$ points, while it is $-8.1$ points for replacement and $-0.4$ points for marked replacement.
With the placebo marker, BLiMP accuracy is 1.2 points above replacement on average, from $-0.3$ to $+2.3$ across seed pairs, and 3.0 points above with marked replacement.

The placebo result also tests whether the frequency interaction simply follows from lower BLiMP accuracy.
Decreases in BLiMP accuracy of similar size can come with very different frequency interactions.
The placebo marker decreases BLiMP accuracy by 1.6 points with an interaction of $-8.9$ points, while masking and marked replacement on BabyLM Strict decrease it by 0.5 to 2.4 points with $-1.9$ to $+1.3$ points.
The frequency interaction depends on whether the model can see the corrupted positions, not on how much BLiMP accuracy decreases.

\paragraph{Changing the inserted tokens keeps the shift.}
Unigram replacement keeps most of the frequency interaction of replacement at all three sizes, $-6.7$, $-10.4$ and $-8.6$ points in \cref{tab:main}.
Marking the unigram tokens removes the shift again.
Marked unigram replacement raises BLiMP over unigram replacement in all nine seed pairs, and its frequency interaction is $-1.2$, $-3.2$ and $-1.8$ points, close to that of masking.
Like marked replacement, marked unigram replacement lowers validation loss as much as masking, within 0.01 nats at all three sizes.
The shift toward frequent words therefore depends on visibility, for both uniform and unigram tokens.

\section{Why Invisible Corruption Shifts Errors Toward Frequent Words}
\label{sec:theory}

We now ask how the best possible predictor predicts the next token under each kind of corruption.
The loss is cross-entropy, so the best prediction is the posterior predictive distribution of the next token given the observed input.
We call it the Bayes-optimal predictor $Q^*$.
Let $h$ be the observed tokens before position $t$, and let $y$ be the next token. We call the original token $x_t$ of \cref{sec:setup} the clean token, and let $\tilde x_t$ be the observed token at $t$, which is $x_t$ if position $t$ is not corrupted and $z_t$ if it is.
Let $P$ be the joint distribution of the clean text and the corruption process. On events about clean tokens alone, $P$ agrees with the distribution of the clean text. Let $r(b)=P(x_t=b\mid h)$ be the probability that the clean token at $t$ is $b$ given $h$.
The history $h$ is observed, so it may itself contain corrupted tokens, and $r$ and $R_h$ below are conditioned on this observed history.
We call
\begin{equation}
  R_h(y)=\sum_b r(b)\,P(y\mid x_t=b,h)
  \label{eq:contextonly}
\end{equation}
the \emph{context-only prediction}, the prediction made without the token at $t$.
The corruption process corrupts each position with probability $p$ and draws $z_t$ from a distribution $q$ that does not depend on the text.

\begin{proposition}[Visible corruption]
\label{prop:visible}
Suppose the input shows whether position $t$ is corrupted.
At a clean position, $Q^*(y)=P(y\mid x_t=\tilde x_t,h)$.
At a corrupted position, $Q^*(y)=R_h(y)$, which depends on neither $\tilde x_t$ nor the draw from $q$ at position $t$.
\end{proposition}

\begin{proposition}[Invisible corruption]
\label{prop:invisible}
Suppose the input does not show whether position $t$ is corrupted. Then
\begin{equation}
  \begin{gathered}
  Q^*(y)=(1-w)\,P(y\mid x_t=\tilde x_t,h)+w\,R_h(y),\\
  \frac{w}{1-w}=\frac{p}{1-p}\cdot\frac{q(\tilde x_t)}{r(\tilde x_t)} .
  \end{gathered}
  \label{eq:invisible}
\end{equation}
\end{proposition}

We call $w$ the \emph{backoff weight}.
\Cref{prop:visible} says that under masking or marked replacement $w=0$ at clean positions and $w=1$ at corrupted positions.
Because the draw from $q$ in marked replacement carries no information about the text, masking and marked replacement have the same Bayes-optimal predictor, which matches their close results in \cref{sec:visibility}.
\Cref{prop:invisible} holds for any $q$ and says three things about replacement.
First, unlike under \cref{prop:visible}, $Q^*$ puts a positive weight $w$ on $R_h$ even at clean positions whenever $p>0$ and $q(\tilde x_t)>0$.
Second, for uniform $q$, $w$ grows as $r(\tilde x_t)$ decreases. $Q^*$ therefore puts more weight on $R_h$ when the token has high surprisal $-\log r(\tilde x_t)$, that is, when the token is unlikely given its context.
For unigram $q$, where $q=\pi$, $w$ grows with $\pi(\tilde x_t)/r(\tilde x_t)$ instead.
Third, $Q^*$ backs off toward the same $R_h$ as under masking, so replacement changes only the weight $w$ on $R_h$.
The propositions describe the loss-minimizing predictor on unlimited data, so they do not cover the loss reductions of \cref{tab:main}, which appear only on the heavily repeated corpus.

\Cref{prop:invisible} asks only whether one position $t$ is corrupted and treats the rest of the input $h$ as given. Over all positions at once, $Q^*$ becomes a weighted sum of the predictions made from every subset of the positions.
For a set $S$ of positions, let $x_S$ and $\tilde x_S$ be the clean and the observed tokens at those positions, as $x_t$ and $\tilde x_t$ are at position $t$.

\begin{table*}[t]
\caption{\textbf{Decomposition of the raw-score frequency interaction of \crep{} against \cnone{}}, mean of three seeds. The two counterfactual interactions are defined in \cref{app:scoring}.}
\label{tab:decomp}
\centering\small
\begin{tabular}{lrrrrrrr}
\toprule
 & \multicolumn{2}{c}{$\beta$} & \multicolumn{2}{c}{Mean $d$} & \multicolumn{3}{c}{$I$ (points)} \\
\cmidrule(lr){2-3}\cmidrule(lr){4-5}\cmidrule(lr){6-8}
Size & \cnone{} & \crep{} & \cnone{} & \crep{} & Observed & Coefficient only & Means and remainder \\
97M & 0.483 & 0.499 & 2.32 & 1.47 & $-8.1$ & $-0.4$ & $-7.6$ \\
287M & 0.515 & 0.547 & 2.33 & 1.54 & $-10.9$ & $-0.9$ & $-9.9$ \\
935M & 0.552 & 0.615 & 2.43 & 1.52 & $-11.3$ & $-1.5$ & $-9.4$ \\
\bottomrule
\end{tabular}
\end{table*}

\begin{proposition}[Backoff over the whole input]
\label{prop:subsets}
Suppose the input does not show which positions are corrupted. Then
\begin{equation}
  \begin{gathered}
  Q^*(y)=\sum_{S}\omega(S)\,P(y\mid x_S=\tilde x_S),\\
  \omega(S)\propto(1-p)^{|S|}\prod_{t\notin S}p\,q(\tilde x_t)\cdot P(x_S=\tilde x_S),
  \end{gathered}
  \label{eq:subsets}
\end{equation}
where $S$ ranges over all subsets of the input positions.
\end{proposition}

\Cref{app:proofs} proves \cref{prop:visible,prop:invisible,prop:subsets} with Bayes' rule.
In \cref{eq:subsets}, $P(y\mid x_S=\tilde x_S)$ predicts the next token from the tokens in $S$ alone, and $\omega(S)$ is the posterior probability, given the observed input, that exactly the positions in $S$ are clean.
As $p\to0$, all weight goes to the full input and $Q^*=P$, \cref{app:proofs}.
As $p\to1$, all weight goes to the empty set, and $Q^*$ becomes the marginal distribution of the next token. For text whose token frequencies do not depend on position, this marginal is the unigram distribution $\pi$.
In this case, the score that $Q^*$ gives a sentence approaches its unigram log-probability, and word frequency alone decides every minimal pair.
Under visible corruption, a clean test sentence has no corrupted positions, so $Q^*=P$ at every $p<1$ by \cref{prop:visible}.
\Cref{prop:subsets} gives $Q^*$ only at $p\to0$ and $p\to1$. It does not say how fast $Q^*$ moves toward the unigram distribution as $p$ grows, so we measure this rate on trained models.
At 97M, the frequency interaction of replacement grows with $p$, while that of masking and marked replacement stays small, \cref{tab:rate}.

\paragraph{Relation to unigram noising.}
\citet{xie2017noising} show that unigram noising acts like interpolating a language model with the unigram distribution.
\Cref{eq:invisible} reduces to this interpolation when $Q^*$ sees only the previous token. $P$ then becomes a bigram prediction, $R_h$ becomes the unigram distribution $\pi$, and $w$ depends only on the previous token.
Beyond this special case, our propositions make two further predictions.
First, by \cref{prop:visible}, marking removes the backoff whatever tokens are inserted, and in \cref{sec:visibility} marking removes most of the shift for uniform and unigram tokens.
Second, unlike in the interpolation of \citet{xie2017noising}, $w$ depends on the history $h$, so among positions with the same previous token, a model should back off more where the rest of the history makes the observed token $\tilde x_t$ unlikely.

\paragraph{A controlled experiment on a Markov source.}
On a first-order Markov source, where $Q^*$ can be computed exactly, we test the second prediction above, \cref{app:markov}.
A temperature sets how predictable the next token is, and we use three temperatures.
At the lowest temperature, among positions with the same previous token, a model trained with replacement backs off more where $Q^*$ backs off more, and marking removes this pattern.
This experiment compares the positions of the backoff and does not measure its size.
We also build a sequence in which each state is followed by the label of its group, so the state alone determines the next token.
A model that relies on the state predicts every label with zero loss. Models trained without corruption or with masking do so, while a model trained with replacement loses more than 1 nat per label, as \cref{prop:invisible} predicts.

\paragraph{Replacement makes sentence probability less sensitive to the input.}
Under SLOR, replacement stays below masking on BLiMP at every size and in every seed pair, but its frequency interaction is close to zero, between $-1.2$ and $+2.3$ points, \cref{tab:scoring}.
We now explain why SLOR removes the frequency interaction of the main results, \cref{tab:main}. Let $d$ be the log-probability difference between the grammatical and the ungrammatical sentence, and call the same difference in unigram log-probability the \emph{unigram difference} $u$. We split $d$ into three parts, \cref{app:scoring},
\begin{equation}
  d = \alpha + \beta u + e,
  \label{eq:split}
\end{equation}
where $\alpha$ is an intercept for each paradigm, $\beta u$ is the \emph{unigram part} with one coefficient $\beta$ shared by all paradigms, and $e$ is the remainder.
The $\beta$ of replacement exceeds that of \cnone{} by 3\% to 11\%, while its mean $d$ is about 35\% smaller.
\Cref{tab:decomp} splits the observed interaction of replacement with two counterfactuals. \cnone{} with the $\beta$ of replacement has an interaction of only $-0.4$ to $-1.5$ points, the coefficient-only column. Replacement with the $\beta$ of \cnone{} keeps $-7.6$ to $-9.9$ points, the means-and-remainder column. Because the sign of $d$ decides whether a pair is correct, a $d$ that is 35\% smaller everywhere would not produce the interaction. Thus, most of the interaction comes from the smaller $\alpha$ and $e$, while $\beta u$ stays about the same.
SLOR subtracts the unigram log-probability from each sentence, so under SLOR a pair is correct when $d-u>0$. By \cref{eq:split}, $d-u=\alpha+(\beta-1)u+e$. Since $\beta$ is about 0.5, \cref{tab:decomp}, the unigram part changes sign, and the same smaller $\alpha$ and $e$ give an interaction of $+1.3$ to $+2.9$ points instead of the $-7.6$ to $-9.9$ under raw scores, \cref{app:scoring}.

The smaller $d$ shows that replacement makes sentence probability less sensitive to the input tokens, the direction that \cref{prop:invisible} predicts.
In a direct measurement, replacing one input token of BabyLM validation text with a random token changes the next-token prediction of the 97M models by 1.3 nats of KL divergence for \crep{}, against 6.1 for \cmark{} and 8.9 for \cnone{}.
\Cref{prop:invisible} also predicts that the backoff weight $w$ grows more with word frequency under unigram replacement, where $q=\pi$, than under replacement. At each position of the same validation text, we fit the $w$ for which $(1-w)P+wR_h$ best matches the prediction of each trained model. In every seed, $w$ rises more steeply with word frequency under unigram replacement than under replacement, and marking removes the difference, \cref{app:weight}.

\begin{figure*}[t]
\centering
\includegraphics[width=\textwidth]{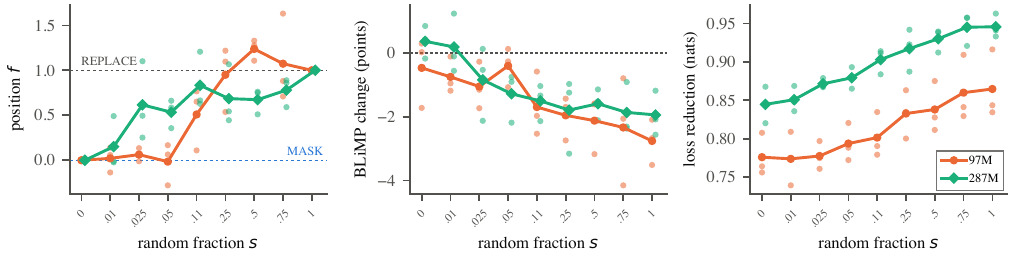}
\caption{\textbf{The $f$ of \cref{eq:fraction}, the BLiMP change from \cnone{} and the loss reduction}, each against the random fraction $s$ at 97M and 287M. Small dots are seeds and lines connect seed means. $s=0$ is masking and $s=1$ is replacement.}
\label{fig:fraction}
\end{figure*}

\section{How Large a Random Fraction Is Tolerable}
\label{sec:fraction}

BERT and its successors mix masking and random-token replacement \citep{devlin2019bert,liu2019roberta}.
With mixed corruption we ask how large the random fraction $s$ can be before the shift appears.
We train the 97M and 287M models with $s\in\{0.01, 0.025, 0.05, 0.111, 0.25, 0.5, 0.75\}$, three seeds each.
To compare the frequency interaction across values of $s$, we place it between masking and replacement of the same seed,
\begin{equation}
  f(s)=\frac{|I_s|-|I_{\textsc{mask}}|}{|I_{\textsc{replace}}|-|I_{\textsc{mask}}|},
  \label{eq:fraction}
\end{equation}
where $I_s$, $I_{\textsc{mask}}$ and $I_{\textsc{replace}}$ are the frequency interactions of the mixture, masking and replacement against \cnone{}.
$f=0$ means the interaction of masking, and $f=1$ means the interaction of replacement.
We call a fraction \emph{tolerable} when its mean $f$ is at most 0.3 and its BLiMP score is at most 1 point below that of masking. Any threshold on mean $f$ from 0.2 to 0.5 and on the BLiMP gap from 0.6 to 1.2 points selects the same fractions at both model sizes.

At 97M, every fraction up to $s=0.05$ is tolerable, \cref{fig:fraction}.
At $s=0.111$, which is the 8:1 mask-to-random ratio of BERT, $f$ is 0.51 with seeds ranging from 0.11 to 0.77.
From $s=0.25$ on, the interaction is at the level of replacement.
At 287M only the smallest tested fraction, $s=0.01$, is tolerable, with mean $f$ of 0.15, although one of the three seeds reaches 0.49.
Larger fractions give mean $f$ of 0.53 to 0.83 and decrease BLiMP accuracy by 0.8 to 1.9 points.
The loss reduction increases with $s$, so the tolerable fractions add almost no loss reduction over masking at either size.
Unlike BERT, our mixture keeps no position with its original token, so we compare only the mask-to-random ratio.

\section{Related Work}
\label{sec:related}

\citet{raffel2020t5} found little difference between objectives with and without random tokens.
\citet{meng2024representation} trace a weakness of masking to the mask token itself, and \citet{cui2020macbert} replace tokens with similar words instead of masks.
Other objectives corrupt the input and let the model see the corruption in different ways.
BART reconstructs masked and deleted spans \citep{lewis2020bart}, and ELECTRA trains a model to detect replaced tokens \citep{clark2020electra}.
Masked objectives are also common in pretraining on small data \citep{samuel2023ltgbert,charpentier2024gptbert}.
Diffusion language models trained by masking also do well when data is repeated \citep{prabhudesai2025diffusion}, and diffusion models can be trained with uniform random tokens \citep{lou2024sedd,sahoo2025duo}. \Cref{app:diffusion} compares the errors of such a model with those of masked diffusion models.
We compare corruptions at matched validation loss and measure how each changes the errors on BLiMP.

\Cref{sec:theory} extends the unigram-noising analysis of \citet{xie2017noising} from the previous token to the history and to visible corruption.
\Cref{prop:subsets} has the form of interpolated smoothing in $n$-gram language models, which mixes predictions from shorter contexts \citep{chen1999smoothing}.
In statistics, noise in a covariate that the analyst cannot see biases the estimated effect of that covariate toward zero \citep{fuller1987measurement}.
Marking corrupted positions is similar to adding a missingness indicator in the statistics of missing data \citep{little2019missing}.

\citet{liu2023samepretraining} show on synthetic data that models with the same pretraining loss can differ downstream.
Loss predicts downstream performance on average \citep{gadre2024overtraining,du2024emergent}, but the prediction is noisier for single tasks \citep{gadre2024overtraining}, and syntactic generalization is not tied to perplexity \citep{hu2020systematic}.
\citet{kim2025infinite} tune regularization and ensembling by validation loss and report better downstream scores.
We find that models with similar loss differ on natural text, with the kind of input corruption as the factor that separates them.

Sentence probability mixes grammaticality with word frequency and length \citep{lau2017grammaticality}, and word frequency shapes how Transformers learn syntactic rules \citep{wei2021frequency}.
FreqBLiMP controls word frequency in BLiMP paradigms \citep{white2026freqblimp}.
Our frequency interaction uses the frequency confound to measure whether errors follow word frequency, and we check that the interaction survives paradigm and length controls.

\section{Conclusion}
\label{sec:conclusion}

With a constant learning rate on BabyLM Strict-Small, random-token replacement and masking lower the final validation loss by similar amounts, but only replacement decreases BLiMP accuracy. Its errors shift toward minimal pairs where the ungrammatical sentence is more likely by word frequency alone.
Most of the shift comes from invisible corruption.
A model that cannot tell which inputs are corrupted gives less weight to tokens that are unlikely in their context and backs off toward the context-only prediction, as the Bayes-optimal analysis predicts.
Marking the corrupted positions removes most of the shift for uniform and unigram tokens alike.
Mixing a small random fraction into masking keeps the shift close to that of masking but adds almost no loss reduction over masking.
When input corruption inserts random tokens into the training data of an autoregressive language model, the corrupted positions should be visible to the model.

\section*{Impact Statement}
This paper presents work whose goal is to advance the field of Machine Learning.
There are many potential societal consequences of our work, none which we feel must be specifically highlighted here.

\section*{AI Disclosure Statement}
We used large language model assistants to help write analysis code and edit the text. The authors designed all experiments and checked every result, claim and line of the paper.

\bibliography{references}
\bibliographystyle{icml2026}

\newpage
\appendix
\crefalias{section}{appendix}
\onecolumn

\section{Limitations}
\label{app:limitations}
We test two amounts of repetition, about 22 epochs on 10M words at three sizes and about 2 epochs on 100M words at the same three sizes.
The two settings differ in both the number of repetitions and the amount of unique data.
Larger models on larger corpora are the next setting to test.
Our corruptions change only the input and keep the targets clean.
Noise that also changes the targets, such as errors in transcribed speech, is a further setting to test for visibility.
Our evidence covers English and models up to 935M parameters.

\section{Proofs}
\label{app:proofs}

Let $m_t\in\{0,1\}$ indicate whether position $t$ is corrupted, $\Pr(m_t=1)=p$, independent of the text.
The observed token is $\tilde x_t=x_t$ if $m_t=0$ and $\tilde x_t=z_t\sim q$ if $m_t=1$, with $z_t$ independent of the text.
Corruption at other positions enters only through $h$, so we condition on $h$ throughout.
The target $y=x_{t+1}$ is clean, and given $x_t=b$ and $h$, $y$ does not depend on $m_t$ or $z_t$.
For cross-entropy, the minimizer is $Q^*(y)=P(y\mid\text{observation})=\sum_b P(x_t=b\mid\text{observation})\,P(y\mid x_t=b,h)$.

\paragraph{Proof of \cref{prop:visible}.}
If $m_t=0$ is observed, then $x_t=\tilde x_t$, so $P(x_t=b\mid h,\tilde x_t,m_t=0)=\mathbb{1}[b=\tilde x_t]$ and $Q^*(y)=P(y\mid x_t=\tilde x_t,h)$.
If $m_t=1$ is observed, then $\tilde x_t=z_t$ is independent of $x_t$ given $h$, so $P(x_t=b\mid h,\tilde x_t,m_t=1)=r(b)$ and $Q^*=R_h$.
Neither $\tilde x_t$ nor $q$ enters.
Masking is the case where $q$ puts all its mass on a token that never occurs in the text, so $\tilde x_t$ reveals $m_t$, and the same two cases apply.
\hfill$\square$

\paragraph{Proof of \cref{prop:invisible}.}
By Bayes' rule,
$P(x_t=b,\tilde x_t\mid h)=(1-p)\,r(b)\,\mathbb{1}[b=\tilde x_t]+p\,r(b)\,q(\tilde x_t)$
and $P(\tilde x_t\mid h)=(1-p)\,r(\tilde x_t)+p\,q(\tilde x_t)$.
Dividing,
$P(x_t=b\mid h,\tilde x_t)=(1-w)\,\mathbb{1}[b=\tilde x_t]+w\,r(b)$ with $w=p\,q(\tilde x_t)/\big((1-p)\,r(\tilde x_t)+p\,q(\tilde x_t)\big)$.
Substituting into the sum above gives \cref{eq:invisible}, and $w/(1-w)=p\,q(\tilde x_t)/\big((1-p)\,r(\tilde x_t)\big)$.
\hfill$\square$

\paragraph{Proof of \cref{prop:subsets}.}
Let $\tilde x$ be the observed input.
Let $m\in\{0,1\}^n$ be the corruption pattern of the $n$ input positions and $S(m)=\{t: m_t=0\}$.
For a next token $y$, summing over the clean sequences $x$ gives
$P(\tilde x,m,y)=\sum_x P(x,y)\prod_{t\in S(m)}(1-p)\,\mathbb{1}[x_t=\tilde x_t]\prod_{t\notin S(m)}p\,q(\tilde x_t)$.
Summing over the clean tokens at the corrupted positions gives
$P(\tilde x,m,y)=(1-p)^{|S|}\prod_{t\notin S}p\,q(\tilde x_t)\cdot P(x_S=\tilde x_S,\,y)$ with $S=S(m)$.
Dividing by $P(\tilde x)=\sum_{m,y}P(\tilde x,m,y)$ and writing $P(x_S=\tilde x_S,y)=P(x_S=\tilde x_S)\,P(y\mid x_S=\tilde x_S)$ gives \cref{eq:subsets}.
For the limits, dividing every $\omega(S)$ by $p^n$ gives $\omega(S)\propto\big((1-p)/p\big)^{|S|}\prod_{t\notin S}q(\tilde x_t)\cdot P(x_S=\tilde x_S)$, where only the first factor depends on $p$.
As $p\to1$, $(1-p)/p\to0$, so the empty set takes all the weight when $q(\tilde x_t)>0$ at every position.
As $p\to0$, $(1-p)/p\to\infty$, so the full input takes all the weight when $P(x=\tilde x)>0$.
\hfill$\square$

\section{Training Recipe}
\label{app:recipe}

Code for training, evaluation and every table and figure is available at {\urlstyle{same}\url{https://github.com/wonsupshin-flitto/random-token-replacement-grammar}}.
All BabyLM scores use the official evaluation pipeline at commit 6f825c2 with transformers 4.51.
The models use pre-norm RMSNorm \citep{zhang2019rmsnorm}, SwiGLU feed-forward layers \citep{shazeer2020glu}, rotary position embeddings \citep{su2024roformer}, grouped-query attention \citep{ainslie2023gqa} and tied input and output embeddings, and train with AdamW \citep{loshchilov2019adamw}.

\begin{table}[h]
\caption{\textbf{Model and training configuration for the BabyLM runs.}}
\label{tab:recipe}
\centering\small
\begin{tabular}{lrrr}
\toprule
 & 97M & 287M & 935M \\
\midrule
Layers & 14 & 24 & 20 \\
Hidden size & 768 & 1024 & 2048 \\
Attention heads / key-value heads & 12 / 2 & 16 / 4 & 16 / 4 \\
Feed-forward size & 2048 & 2816 & 5632 \\
Learning rate, constant after warmup & $6\times10^{-4}$ & $3\times10^{-4}$ & $2.5\times10^{-4}$ \\
\midrule
\multicolumn{4}{l}{Shared: vocabulary 16,000, context 2,048, batch 8, 20,700 steps, warmup 300 steps, AdamW $\beta=(0.9,0.95)$,} \\
\multicolumn{4}{l}{weight decay 0.1, gradient clipping 1.0, bf16, corruption rate $p=0.15$, mask token id 1, seeds 1337, 1338, 1339.} \\
\bottomrule
\end{tabular}
\end{table}

The corruption-rate runs change only $p$.
The cosine runs decay the learning rate after the 300 warmup steps to one tenth of its peak at step 20,700. The \cnone{} runs of this setting use the same schedule.
Validation loss is computed every 300 steps.
Checkpoints are kept every 1,800 steps for the matched-loss comparison, together with the final and minimum-loss checkpoints.
For a given seed, all conditions start from the same initial weights and see the same batches.
The corruption marker of \cmark{} is initialized at zero, so it does not change the initial weights.
\crep{} draws from all 16,000 token ids, so it returns the mask id or the original token with probability $1/16{,}000$ each.
Marked replacement marks every corrupted position, including the rare ones where the drawn token equals the original.

\section{Full Results}
\label{app:full}

\Cref{tab:seeds} lists the final-checkpoint scores of the main conditions.
FreqBLiMP frequent and rare are the two halves of FreqBLiMP built from frequent and rare words.

\begin{table}[h]
\caption{Final-checkpoint scores per seed (1337 / 1338 / 1339) and their mean, in percent.}
\label{tab:seeds}
\centering\small
\begin{tabular}{lllr}
\toprule
Benchmark & Size & Condition & Seeds (mean) \\
\midrule
BLiMP & 97M & \cnone{} & 65.95 / 65.05 / 65.69 (65.56) \\
BLiMP & 97M & \crep{} & 62.44 / 62.96 / 63.02 (62.81) \\
BLiMP & 97M & \cmask{} & 64.23 / 65.08 / 65.99 (65.10) \\
BLiMP & 97M & \cmark{} & 65.71 / 65.85 / 66.01 (65.86) \\
BLiMP & 97M & \cuni{} & 64.89 / 64.46 / 63.69 (64.35) \\
\addlinespace
BLiMP & 287M & \cnone{} & 63.93 / 64.19 / 65.05 (64.39) \\
BLiMP & 287M & \crep{} & 61.85 / 61.63 / 63.87 (62.45) \\
BLiMP & 287M & \cmask{} & 64.36 / 65.04 / 64.88 (64.76) \\
BLiMP & 287M & \cmark{} & 64.54 / 64.63 / 65.66 (64.95) \\
BLiMP & 287M & \cuni{} & 62.59 / 63.58 / 62.53 (62.90) \\
\addlinespace
BLiMP & 935M & \cnone{} & 63.53 / 64.92 / 63.95 (64.13) \\
BLiMP & 935M & \crep{} & 61.18 / 61.12 / 61.54 (61.28) \\
BLiMP & 935M & \cmask{} & 63.11 / 64.77 / 63.83 (63.90) \\
BLiMP & 935M & \cmark{} & 63.52 / 63.84 / 63.10 (63.48) \\
\midrule
Zorro & 97M & \cnone{} & 78.95 / 78.85 / 78.02 (78.61) \\
Zorro & 97M & \crep{} & 77.30 / 74.73 / 76.07 (76.04) \\
Zorro & 97M & \cmask{} & 76.60 / 76.80 / 78.67 (77.35) \\
Zorro & 97M & \cmark{} & 78.60 / 76.71 / 79.49 (78.26) \\
Zorro & 97M & \cuni{} & 76.67 / 75.61 / 74.92 (75.73) \\
\addlinespace
Zorro & 287M & \cnone{} & 75.56 / 75.38 / 76.69 (75.87) \\
Zorro & 287M & \crep{} & 73.35 / 74.59 / 76.20 (74.71) \\
Zorro & 287M & \cmask{} & 76.83 / 78.41 / 75.50 (76.91) \\
Zorro & 287M & \cmark{} & 75.95 / 73.50 / 75.69 (75.05) \\
Zorro & 287M & \cuni{} & 74.56 / 73.63 / 73.99 (74.06) \\
\addlinespace
Zorro & 935M & \cnone{} & 76.61 / 75.04 / 78.71 (76.79) \\
Zorro & 935M & \crep{} & 73.13 / 70.70 / 71.24 (71.69) \\
Zorro & 935M & \cmask{} & 73.74 / 77.24 / 75.38 (75.45) \\
Zorro & 935M & \cmark{} & 74.42 / 75.21 / 71.36 (73.66) \\
\midrule
FreqBLiMP frequent & 97M & \cnone{} & 63.76 / 63.17 / 64.34 (63.76) \\
FreqBLiMP frequent & 97M & \crep{} & 61.34 / 61.45 / 61.74 (61.51) \\
FreqBLiMP frequent & 97M & \cmask{} & 63.04 / 63.23 / 64.82 (63.70) \\
FreqBLiMP frequent & 97M & \cmark{} & 63.82 / 63.66 / 64.68 (64.05) \\
FreqBLiMP frequent & 97M & \cuni{} & 63.31 / 63.16 / 62.61 (63.02) \\
\addlinespace
FreqBLiMP frequent & 287M & \cnone{} & 62.36 / 62.34 / 63.42 (62.71) \\
FreqBLiMP frequent & 287M & \crep{} & 60.07 / 60.54 / 62.38 (61.00) \\
FreqBLiMP frequent & 287M & \cmask{} & 61.96 / 62.73 / 63.41 (62.70) \\
FreqBLiMP frequent & 287M & \cmark{} & 62.48 / 62.88 / 64.09 (63.15) \\
FreqBLiMP frequent & 287M & \cuni{} & 60.84 / 61.95 / 61.20 (61.33) \\
\addlinespace
FreqBLiMP frequent & 935M & \cnone{} & 62.48 / 62.34 / 61.81 (62.21) \\
FreqBLiMP frequent & 935M & \crep{} & 58.96 / 60.09 / 60.35 (59.80) \\
FreqBLiMP frequent & 935M & \cmask{} & 61.23 / 62.96 / 62.03 (62.07) \\
FreqBLiMP frequent & 935M & \cmark{} & 62.07 / 61.81 / 61.08 (61.65) \\
\midrule
FreqBLiMP rare & 97M & \cnone{} & 60.66 / 60.52 / 61.63 (60.94) \\
FreqBLiMP rare & 97M & \crep{} & 60.12 / 59.88 / 59.47 (59.82) \\
FreqBLiMP rare & 97M & \cmask{} & 59.77 / 60.60 / 61.67 (60.68) \\
FreqBLiMP rare & 97M & \cmark{} & 60.70 / 60.16 / 61.54 (60.80) \\
FreqBLiMP rare & 97M & \cuni{} & 59.82 / 60.46 / 59.61 (59.96) \\
\addlinespace
FreqBLiMP rare & 287M & \cnone{} & 59.23 / 59.07 / 60.00 (59.43) \\
FreqBLiMP rare & 287M & \crep{} & 58.65 / 58.77 / 60.07 (59.16) \\
FreqBLiMP rare & 287M & \cmask{} & 59.97 / 59.52 / 60.59 (60.03) \\
FreqBLiMP rare & 287M & \cmark{} & 59.95 / 59.38 / 61.29 (60.21) \\
FreqBLiMP rare & 287M & \cuni{} & 58.44 / 59.15 / 58.98 (58.86) \\
\addlinespace
FreqBLiMP rare & 935M & \cnone{} & 59.46 / 59.25 / 59.57 (59.43) \\
FreqBLiMP rare & 935M & \crep{} & 57.31 / 57.95 / 58.32 (57.86) \\
FreqBLiMP rare & 935M & \cmask{} & 57.85 / 60.33 / 59.47 (59.22) \\
FreqBLiMP rare & 935M & \cmark{} & 58.95 / 59.74 / 58.74 (59.14) \\
\bottomrule
\end{tabular}
\end{table}

\begin{table}[t]
\caption{\textbf{Two further benchmarks, final checkpoint.} Each cell is the difference between two conditions of the same seed, averaged over three seeds, in points. FreqBLiMP uses its frequent-word half.}
\label{tab:bench}
\centering
\small
\setlength{\tabcolsep}{4pt}
\begin{tabular}{lrrrr}
\toprule
 & \multicolumn{2}{c}{\crep{} $-$ \cmask{}} & \multicolumn{2}{c}{\cmark{} $-$ \crep{}} \\
\cmidrule(lr){2-3}\cmidrule(lr){4-5}
Size & Zorro & FreqBLiMP & Zorro & FreqBLiMP \\
\midrule
97M  & $-1.32$ & $-2.19$ & $+2.23$ & $+2.54$ \\
287M & $-2.20$ & $-1.70$ & $+0.33$ & $+2.15$ \\
935M & $-3.76$ & $-2.27$ & $+1.98$ & $+1.85$ \\
\bottomrule
\end{tabular}
\end{table}

On Zorro, replacement is below masking in seven of nine seed pairs, and the frequency interaction of replacement against masking pooled over sizes is $-1.6$ points with interval $[-2.0, -1.2]$.

\section{Analysis Details}
\label{app:analysis}

\paragraph{Matched-loss comparison.}
\phantomsection\label{app:matched}
For each size and seed, we pair every saved \crep{} checkpoint with the \cmask{} checkpoint of the same seed whose validation loss is closest.
We drop checkpoint pairs that differ by more than 0.05 nats.
The checkpoints are those kept every 1,800 steps, scored on the reduced BLiMP set that the BabyLM pipeline uses for fast evaluation, not the full filtered set of \cref{sec:setup}.
Checkpoint pairs come from any point of training, before or after the minimum.

The same procedure with \cmark{} in place of \cmask{} at 97M gives \cmark{} 2.2, 2.1 and 2.6 points above \crep{} for the three seeds.

For the frequency interaction at matched loss, we take the reduced-set predictions of \crep{} and \cmask{} and interpolate them at 20 points of the validation-loss range that the two trajectories share. We do this separately before and after the minimum of each trajectory and average over the 20 points.
After the minimum, the interaction of \crep{} against \cmask{} is $-4.8$, $-9.7$ and $-5.5$ points at 97M, $-6.8$, $-7.1$ and $-8.9$ points at 287M, and $-7.5$, $-8.6$ and $-6.4$ points at 935M.
Before the minimum, where the shared range covers only the first few checkpoints, it is $-3.5$, $-5.8$ and $-2.1$ points at 97M, $-6.0$, $+1.1$ and $+1.4$ points at 287M, and $-2.1$, $+0.1$ and $+1.8$ points at 935M.

\begin{table}[t]
\caption{\textbf{Matched-loss comparison of \crep{} and \cmask{}.} Pairs is the number of checkpoint pairs. Values are \crep{} minus \cmask{} in BLiMP points.}
\label{tab:matched}
\centering\small\setlength{\tabcolsep}{4pt}
\begin{tabular}{lrrr}
\toprule
Size & Pairs & Mean & Per seed \\
\midrule
97M  & 31 & $-2.05$ & $-1.54$, $-3.63$, $-1.01$ \\
287M & 28 & $-2.12$ & $-2.85$, $-1.71$, $-0.92$ \\
935M & 20 & $-2.02$ & $-2.04$, $-1.80$, $-2.16$ \\
\bottomrule
\end{tabular}
\end{table}

\paragraph{Paradigm and length control.}
\phantomsection\label{app:covariate}
Frequency-adverse and frequency-favorable pairs differ in paradigm and in length.
A sentence with more tokens has a lower unigram log-probability, so the length difference between the two sentences correlates with the group, with correlation 0.40.
We fit a linear model of the pair-level difference $\Delta_i$ on the group indicator, with a fixed effect for each paradigm and the length difference in tokens as a covariate.
The coefficient of the group indicator is the controlled frequency interaction.
Intervals come from 2,000 bootstrap samples that resample pairs within each paradigm.

A model that relies more on word frequency also prefers shorter sentences, because each extra word lowers the unigram log-probability. The length control therefore removes part of the shift itself.
At 287M, marked replacement keeps about half of the controlled interaction of replacement.

\begin{table*}[t]
\caption{\textbf{Frequency interaction before and after control}, in points, with 95\% intervals for the controlled value. Adverse and Favorable are the BLiMP change on frequency-adverse and frequency-favorable pairs, and Raw is their difference.}
\label{tab:covariate}
\centering\small
\begin{tabular}{llrrrrr}
\toprule
Contrast & Size & Adverse & Favorable & Raw & Paradigm only & Paradigm and length \\
\midrule
\crep{} $-$ \cnone{} & 97M  & $-6.76$ & $+1.35$ & $-8.11$ & $-7.35$  & $-5.19$ $[-5.99, -4.45]$ \\
                       & 287M & $-7.60$ & $+3.34$ & $-10.93$ & $-12.65$ & $-10.62$ $[-11.40, -9.82]$ \\
                       & 935M & $-9.05$ & $+2.22$ & $-11.27$ & $-12.55$ & $-10.26$ $[-11.06, -9.49]$ \\
\cmark{} $-$ \crep{}   & 97M  & $+6.82$ & $-0.87$ & $+7.69$ & $+6.99$  & $+4.38$ $[3.64, 5.13]$ \\
                       & 287M & $+6.99$ & $-1.53$ & $+8.52$ & $+8.46$  & $+5.40$ $[4.65, 6.19]$ \\
                       & 935M & $+6.19$ & $-1.60$ & $+7.79$ & $+8.88$  & $+6.39$ $[5.60, 7.17]$ \\
\cmark{} $-$ \cnone{}  & 97M  & $+0.06$ & $+0.48$ & $-0.42$ & $-0.36$  & $-0.81$ $[-1.55, -0.09]$ \\
                       & 287M & $-0.60$ & $+1.81$ & $-2.41$ & $-4.19$  & $-5.22$ $[-5.95, -4.51]$ \\
                       & 935M & $-2.86$ & $+0.62$ & $-3.48$ & $-3.67$  & $-3.87$ $[-4.63, -3.15]$ \\
\cmask{} $-$ \cnone{}  & 97M  & $-1.61$ & $+0.53$ & $-2.14$ & $-0.41$  & $-0.68$ $[-1.42, 0.04]$ \\
                       & 287M & $-0.39$ & $+1.09$ & $-1.48$ & $-2.03$  & $-2.56$ $[-3.30, -1.78]$ \\
                       & 935M & $-2.39$ & $+0.95$ & $-3.34$ & $-3.40$  & $-3.00$ $[-3.79, -2.28]$ \\
\bottomrule
\end{tabular}
\end{table*}

\paragraph{Alternative scoring.}
\phantomsection\label{app:scoring}
We rescore the final checkpoints with three scores on the BLiMP filtered set, \cref{tab:scoring}.
Each score replaces the sentence log-probability in the judgment of \cref{sec:setup}, so a pair is correct when the grammatical sentence has the higher score.
Raw is the sentence log-probability, as in the main results.
SLOR subtracts the unigram log-probability of the sentence and is not divided by length, since the two sentences of a pair have nearly the same length.
Differing tokens sums the log-probability only over the tokens that remain after removing the longest common prefix and suffix of the two token sequences.
Correct answers under raw scoring match the official BabyLM predictions in all but 0.013\% of pairs.

The unigram distribution $\pi$ is estimated from training-set token counts with add-one smoothing.
We fit \cref{eq:split} by least squares, with one intercept $\alpha$ per paradigm and one coefficient $\beta$ shared by all paradigms, and call $e$ the remainder.
\Cref{tab:decomp} reports $\beta$, the mean of $d$, and two counterfactual interactions.
The coefficient-only interaction combines $\alpha$ and $e$ of \cnone{} with $\beta$ of \crep{}.
The means-and-remainder interaction combines $\alpha$ and $e$ of \crep{} with $\beta$ of \cnone{}. Under SLOR, where a pair is correct when $d-u>0$, the means-and-remainder interaction is $+2.9$, $+2.0$ and $+1.3$ points at 97M, 287M and 935M, mean of three seeds.
The $\beta$ of \crep{} exceeds that of \cnone{} in all nine seed pairs, while the $\beta$ of \cmask{} and \cmark{} stays within 0.08 of \cnone{}.

\begin{table}[t]
\caption{\textbf{BLiMP under three scores.} R$-$M is \crep{} minus \cmask{} in points, with the number of negative seed pairs in parentheses. $I$ columns are frequency interactions against \cnone{} in points.}
\label{tab:scoring}
\centering\small
\begin{tabular}{llrrrr}
\toprule
Score & Size & R$-$M & $I$ \crep{} & $I$ \cmask{} & $I$ \cmark{} \\
\midrule
Raw & 97M & $-2.29$ (3) & $-8.1$ & $-2.1$ & $-0.4$ \\
 & 287M & $-2.31$ (3) & $-10.9$ & $-1.5$ & $-2.4$ \\
 & 935M & $-2.62$ (3) & $-11.3$ & $-3.3$ & $-3.5$ \\
\midrule
SLOR & 97M & $-2.01$ (3) & $+2.3$ & $-0.2$ & $+1.3$ \\
 & 287M & $-1.55$ (3) & $+0.7$ & $+0.7$ & $+0.2$ \\
 & 935M & $-1.97$ (3) & $-1.2$ & $-0.7$ & $-0.8$ \\
\midrule
Differing & 97M & $-1.45$ (2) & $-2.5$ & $+1.2$ & $+2.7$ \\
tokens & 287M & $-0.60$ (2) & $-7.9$ & $+1.0$ & $-1.6$ \\
 & 935M & $-1.40$ (3) & $-7.8$ & $-1.0$ & $-0.8$ \\
\bottomrule
\end{tabular}
\end{table}

\paragraph{Backoff weight on BabyLM text.}
\phantomsection\label{app:weight}
We measure how the backoff weight $w$ of \cref{eq:invisible} depends on surprisal and on word frequency at 97M, at the 4,096 validation positions of the KL measurement in \cref{sec:theory}.
At each position we approximate $P(y\mid x_t=\tilde x_t,h)$, $r$ and $R_h$ with the \cnone{} model of the same seed.
$R_h$ sums over the 128 tokens with the highest $r$, which hold 0.998 of its mass at the median.
We keep the positions where $P$ and $R_h$ differ by at least 0.5 nats of KL divergence, about 2,100 per seed, since $w$ cannot be recovered where the two coincide.
We group these positions into $5\times5$ bins of surprisal $-\log r(\tilde x_t)$ and unigram log-probability $\log\pi(\tilde x_t)$.
In each bin we fit the $w$ for which $(1-w)P+wR_h$ is closest in KL divergence to the prediction of the model trained under each condition, and we regress the log-odds of $w$ on the two bin means.
\Cref{eq:invisible} predicts a steeper slope on $\log\pi(\tilde x_t)$ under unigram replacement, where $q=\pi$, than under replacement, and no difference once the corrupted positions are marked.
\Cref{tab:weight} confirms both predictions in every seed.
On synthetic predictions that follow \cref{eq:invisible} exactly, the same fit gives a difference of 0.75, far above the trained models, so we read only the sign of the difference in trained models.

\begin{table}[h]
\caption{\textbf{Difference in the slope of the log-odds of the fitted backoff weight on $\log\pi(\tilde x_t)$}, 97M. The last column is the first column minus the second. Intervals are 95\% intervals from 2,000 resamples of positions, with both conditions of a pair on the same positions.}
\label{tab:weight}
\centering\small
\begin{tabular}{lrrr}
\toprule
Seed & \cuni{} $-$ \crep{} & \cunimark{} $-$ \cmark{} & Difference \\
\midrule
1337 & $+0.16$ $[0.13, 0.19]$ & $+0.02$ $[-0.01, 0.05]$ & $+0.14$ $[0.10, 0.18]$ \\
1338 & $+0.12$ $[0.09, 0.15]$ & $+0.04$ $[0.01, 0.07]$ & $+0.09$ $[0.04, 0.12]$ \\
1339 & $+0.12$ $[0.09, 0.15]$ & $+0.00$ $[-0.03, 0.03]$ & $+0.12$ $[0.08, 0.16]$ \\
\bottomrule
\end{tabular}
\end{table}

\paragraph{Seed-level uncertainty.}
\phantomsection\label{app:seeds}
\Cref{tab:seedpairs} adds the variation across training runs, which the pair-resampling intervals of the main text do not include.

\begin{table*}[t]
\caption{\textbf{Seed-pair effects against \cnone{}} in points, final checkpoint, BLiMP filtered set. Each entry is the mean over three seed pairs with a 95\% $t$ interval with two degrees of freedom, and the number of negative seed pairs in parentheses.}
\label{tab:seedpairs}
\centering\small
\begin{tabular}{llll}
\toprule
Size & Condition & $\Delta$BLiMP & $I$ \\
\midrule
97M & \crep{} & $-2.75$ $[-4.51, -0.99]$ (3) & $-8.1$ $[-13.9, -2.3]$ (3) \\
 & \cmask{} & $-0.47$ $[-3.17, +2.24]$ (1) & $-2.1$ $[-3.9, -0.4]$ (3) \\
 & \cmark{} & $+0.29$ $[-0.99, +1.58]$ (1) & $-0.4$ $[-3.1, +2.2]$ (2) \\
 & \cuni{} & $-1.21$ $[-3.01, +0.58]$ (3) & $-6.7$ $[-8.1, -5.4]$ (3) \\
 & \cunimark{} & $-0.38$ $[-2.76, +2.01]$ (2) & $-1.2$ $[-5.5, +3.0]$ (3) \\
\midrule
287M & \crep{} & $-1.94$ $[-3.68, -0.21]$ (3) & $-10.9$ $[-15.4, -6.4]$ (3) \\
 & \cmask{} & $+0.37$ $[-0.90, +1.64]$ (1) & $-1.5$ $[-5.0, +2.0]$ (3) \\
 & \cmark{} & $+0.55$ $[+0.31, +0.80]$ (0) & $-2.4$ $[-11.9, +7.1]$ (2) \\
 & \cuni{} & $-1.49$ $[-3.89, +0.91]$ (3) & $-10.4$ $[-17.7, -3.2]$ (3) \\
 & \cunimark{} & $+0.69$ $[-1.19, +2.58]$ (1) & $-3.2$ $[-6.0, -0.3]$ (3) \\
\midrule
935M & \crep{} & $-2.85$ $[-4.90, -0.81]$ (3) & $-11.3$ $[-23.5, +1.0]$ (3) \\
 & \cmask{} & $-0.23$ $[-0.64, +0.18]$ (3) & $-3.3$ $[-6.3, -0.4]$ (3) \\
 & \cmark{} & $-0.65$ $[-2.05, +0.75]$ (3) & $-3.5$ $[-11.0, +4.0]$ (3) \\
 & \cuni{} & $-2.57$ $[-4.41, -0.72]$ (3) & $-8.6$ $[-16.5, -0.8]$ (3) \\
 & \cunimark{} & $-0.58$ $[-4.70, +3.55]$ (2) & $-1.8$ $[-7.9, +4.4]$ (2) \\
\bottomrule
\end{tabular}
\end{table*}

\paragraph{Next-token errors on validation text.}
\phantomsection\label{app:textfreq}
We split the BabyLM validation text into 371 non-overlapping windows of 2,048 tokens and score every position with the final checkpoints.
At each position where the top prediction $\hat y$ differs from the correct token $y$, we record $\log\pi(\hat y)-\log\pi(y)$, with $\pi$ as in \cref{app:scoring}.
We also group positions into ten equal-count bins by $\log\pi(y)$ and average the loss in each bin.
Intervals resample windows 2,000 times.
At 935M, where replacement and masking reach nearly the same validation loss, replacement has a higher loss than masking on the rarest tenth of target tokens, by 0.50 nats, and a lower loss on most other tokens.

\begin{table}[h]
\caption{\textbf{Next-token errors on BabyLM validation text}, final checkpoint, mean of three seeds. Error frequency is the mean of $\log\pi(\hat y)-\log\pi(y)$ over wrong top predictions, in nats. Rarest tenth is the loss on the tenth of positions with the rarest correct token, as a difference from \cmask{}.}
\label{tab:textfreq}
\centering\small
\begin{tabular}{lrrrrrrrr}
\toprule
 & \multicolumn{3}{c}{Validation loss} & \multicolumn{3}{c}{Error frequency} & \multicolumn{2}{c}{Rarest tenth} \\
\cmidrule(lr){2-4}\cmidrule(lr){5-7}\cmidrule(lr){8-9}
Size & \crep{} & \cmask{} & \cmark{} & \crep{} & \cmask{} & \cmark{} & \crep{} & \cmark{} \\
\midrule
97M  & 3.341 & 3.430 & 3.434 & 1.14 & 1.02 & 1.02 & $+0.09$ & $-0.00$ \\
287M & 3.926 & 4.024 & 4.046 & 0.98 & 0.86 & 0.86 & $+0.23$ & $+0.04$ \\
935M & 4.322 & 4.330 & 4.338 & 0.96 & 0.83 & 0.82 & $+0.50$ & $+0.09$ \\
\bottomrule
\end{tabular}
\end{table}

On the positions where \crep{}, \cmask{} and \cmark{} of the same seed are all wrong, the difference in error frequency between \crep{} and \cmask{} is $+0.05$ to $+0.15$ nats and between \crep{} and \cmark{} $+0.08$ to $+0.15$ nats in each seed. Between \cmark{} and \cmask{} it is $-0.04$ to $+0.03$ nats.
Averaged over seeds, \crep{} exceeds \cmask{} by 0.09 to 0.12 nats and \cmark{} by 0.09 to 0.13 nats at the three sizes.
The difference in error frequency between \crep{} and \cmask{} has 95\% intervals $[0.11, 0.13]$, $[0.11, 0.13]$ and $[0.12, 0.14]$ at the three sizes, and between \cmark{} and \cmask{} $[-0.01, 0.01]$, $[-0.01, 0.00]$ and $[-0.01, 0.00]$.

\paragraph{Replaced-token detection.}
At 97M we also add to \crep{} a replaced-token detection loss \citep{clark2020electra}, with weight 1.
A linear head predicts at each input position whether the token was replaced.
This condition keeps the frequency interaction of replacement, $-9.0$ points, and decreases BLiMP accuracy by 1.7 points.
A loss that teaches the model to detect replaced tokens thus leaves the shift in place, while the corruption marker removes most of it, \cref{sec:visibility}.

\paragraph{Corruption rate.}
\Cref{tab:rate} gives the BLiMP change and the frequency interaction of \crep{}, \cmask{} and \cmark{} against \cnone{} at the three corruption rates, at 97M and the final checkpoint.

\begin{table}[h]
\caption{\textbf{Changes against \cnone{} at three corruption rates $p$}, 97M, final checkpoint, mean of three seeds, in points.}
\label{tab:rate}
\centering\small\setlength{\tabcolsep}{3.5pt}
\begin{tabular}{lrrrrrr}
\toprule
 & \multicolumn{3}{c}{$\Delta$BLiMP} & \multicolumn{3}{c}{$I$} \\
\cmidrule(lr){2-4}\cmidrule(lr){5-7}
$p$ & 0.05 & 0.15 & 0.30 & 0.05 & 0.15 & 0.30 \\
\midrule
\crep{}  & $-2.54$ & $-2.75$ & $-2.56$ & $-6.0$ & $-8.1$ & $-12.0$ \\
\cmask{} & $-0.93$ & $-0.47$ & $-0.89$ & $-3.1$ & $-2.1$ & $-3.5$ \\
\cmark{} & $-0.76$ & $+0.29$ & $-0.27$ & $-2.5$ & $-0.4$ & $-3.3$ \\
\bottomrule
\end{tabular}
\end{table}

\paragraph{BabyLM Strict.}
\phantomsection\label{app:strict}
\Cref{tab:strict} gives the final validation loss of the four conditions on BabyLM Strict, the 100M-word corpus.

\begin{table}[h]
\caption{\textbf{Final validation loss on BabyLM Strict, mean of three seeds, in nats.}}
\label{tab:strict}
\centering\small
\begin{tabular}{lrrrr}
\toprule
Size & \cnone{} & \crep{} & \cmask{} & \cmark{} \\
\midrule
97M  & 2.733 & 2.803 & 2.769 & 2.766 \\
287M & 2.623 & 2.689 & 2.653 & 2.653 \\
935M & 2.652 & 2.715 & 2.694 & 2.674 \\
\bottomrule
\end{tabular}
\end{table}

\section{Markov Source}
\label{app:markov}

This section gives the Markov experiment of \cref{sec:theory}.
The source is a first-order Markov chain over 1,024 states, where a temperature $T\in\{0.2, 0.5, 2.0\}$ sets how predictable the next token is.
We train a 271.6M-parameter model on 2M tokens from each chain, with three seeds per condition.
There the true next-token distribution is known, so $Q^*$ can be computed exactly with a forward filter.

\paragraph{Position-level comparison.}
The excess loss at a position is the cross-entropy minus the entropy of the true next-token distribution.
For each clean validation position we compute the excess loss for the trained model at the minimum-loss checkpoint and for $Q^*$ with $p=0.15$ and uniform $q$.
We then take the Spearman correlation $\rho$ between the excess loss of the trained model and that of $Q^*$ within each previous-token state, where state frequency cannot drive the result.
On the most predictable source, $T=0.2$, the correlation is 0.49 to 0.51 for replacement in all three seeds, and at most 0.07 for \cnone{}, masking and marked replacement, \cref{tab:markov}.
At the positions where $Q^*$ backs off most, the top tenth, replacement has an excess loss of 0.86 nats against 0.19 for \cnone{}.
The trained model backs off more than $Q^*$, whose excess loss at the same positions is 0.15 nats.
We call the part of the excess loss that depends on context beyond the previous token the \emph{context term}. On this source, marking the corrupted positions lowers the context term from 0.118 to 0.011 nats, close to the 0.005 nats of masking, \cref{tab:markovmain}.
On the least predictable source, $T=2.0$, the context term of $Q^*$ is below 0.001 nats, so the backoff of $Q^*$ depends almost only on the previous token, and the context terms of the trained models are also below 0.001 nats.
At $T=0.5$, the context term of \crep{} is the largest among the trained models, 0.019 nats against 0.003 to 0.014 nats, while the within-state correlation is zero for every condition.

\begin{table}[t]
\caption{\textbf{Markov source}, minimum-loss checkpoint, mean of three seeds, two for \crep{} at $T=2.0$. The context term, in nats, and $\rho$ are defined in this section.}
\label{tab:markovmain}
\centering
\small
\setlength{\tabcolsep}{4pt}
\begin{tabular}{lrrrrrr}
\toprule
 & \multicolumn{3}{c}{Context term} & \multicolumn{3}{c}{$\rho$} \\
\cmidrule(lr){2-4}\cmidrule(lr){5-7}
$T$ & 0.2 & 0.5 & 2.0 & 0.2 & 0.5 & 2.0 \\
\midrule
\cnone{} & 0.002 & 0.003 & 0.000 & 0.00 & 0.00 & 0.00 \\
\crep{}  & 0.118 & 0.019 & 0.000 & 0.50 & 0.00 & 0.00 \\
\cmask{} & 0.005 & 0.010 & 0.000 & 0.02 & 0.00 & 0.00 \\
\cmark{} & 0.011 & 0.014 & 0.000 & 0.02 & 0.00 & 0.00 \\
$Q^*$    & 0.015 & 0.029 & 0.000 & -- & -- & -- \\
\bottomrule
\end{tabular}
\end{table}

Row $i$ of the transition matrix is the softmax of a logit vector after division by the temperature $T$. The logits are drawn independently from a standard normal distribution with seed 0, and all temperatures share them.
The training set has 2M tokens and the validation set 0.2M tokens from the same chain.
The 271.6M-parameter model is the 287M BabyLM architecture with a vocabulary of 1,025, where the extra id is the mask token.
It trains for 8,000 steps with batch 8, context 2,048 and a constant learning rate of $3\times10^{-4}$ after 300 warmup steps.
We use the checkpoint with the lowest validation loss, at 500 to 2,000 steps.

The context term is computed from the validation positions grouped by their previous token $c$.
For each $c$, let $G_c(y)$ be the mean over these positions of $\log Q_t(y)$, where $Q_t$ is the prediction of the trained model at position $t$, and let $Z_c=\sum_y \exp G_c(y)$.
The context term is the mean of $-\log Z_c$ weighted by the number of positions of each $c$.
It is zero when the prediction depends only on the previous token, and positive otherwise.
The correlation $\rho$ is the Spearman correlation between the excess loss of the trained model and that of $Q^*$, within each previous-token state with at least 20 positions, averaged over states with weights equal to their numbers of positions.

\begin{table}[h]
\caption{\textbf{Within-state Spearman correlation $\rho$, per seed.}}
\label{tab:markov}
\centering\small
\begin{tabular}{lrrrr}
\toprule
Source & \cnone{} & \crep{} & \cmask{} & \cmark{} \\
\midrule
$T=0.2$ & 0.00 / 0.00 / 0.00 & 0.49 / 0.51 / 0.51 & 0.02 / 0.01 / 0.02 & 0.00 / 0.07 / 0.01 \\
$T=0.5$ & 0.00 / 0.00 / 0.00 & 0.00 / 0.00 / 0.00 & 0.00 / 0.00 / 0.00 & 0.00 / 0.00 / 0.00 \\
$T=2.0$ & 0.00 / 0.00 / 0.00 & 0.00 / 0.00 & 0.00 / 0.00 / $-0.01$ & 0.00 / 0.00 / 0.00 \\
\bottomrule
\end{tabular}
\end{table}

One \crep{} run at $T=2.0$ is excluded because its rerun did not reproduce the original minimum-loss checkpoint.

\paragraph{Source with summary tokens.}
We take the state path of the $T=0.5$ chain, 2M training states and 0.2M validation states, and write it as $a_1 b_1 a_2 b_2 \dots$.
Here $a_t$ is the state and $b_t = 1024 + g(a_t)$ is the summary token, where $g$ is a fixed partition of the 1,024 states into $k\in\{1, 32, 1024\}$ groups.
The vocabulary has $1024 + k + 1$ entries, the last one being the mask token.
The state path, its entropy and the number of training tokens, 4M, are the same for every $k$.
Training uses the same recipe as the main Markov runs.

\Cref{prop:invisible} implies that under invisible corruption a model gives less weight to a clean token even when that token alone fixes the next one.
The summary token is fully determined by the state just before it, so a model that gives full weight to its input predicts every summary token with zero loss.
With $k=1$ the summary token carries no information, and with $k=1024$ it copies the state.
We train the same model with \cnone{}, \crep{} and \cmask{}, three seeds each.
Models trained with \cnone{} and \cmask{} predict the summary token exactly, \cref{tab:copy}.
Models trained with \crep{} have a loss of 1.24 and 1.43 nats per summary token at $k=32$ and $k=1024$, in every seed.
At the minimum-loss checkpoint this loss is already 0.10 to 0.16 nats for \crep{} and at most 0.001 nats for the other two conditions.

\begin{table}[h]
\caption{\textbf{Loss at summary-token positions on clean validation input}, in nats, mean of three seeds. $Q^*$ is the Bayes-optimal predictor under the corruption process of \crep{}, \cref{sec:theory}.}
\label{tab:copy}
\centering
\small
\begin{tabular}{lrrrrrrr}
\toprule
 & \multicolumn{3}{c}{Final} & \multicolumn{3}{c}{Minimum loss} & \\
\cmidrule(lr){2-4}\cmidrule(lr){5-7}
$k$ & \cnone{} & \crep{} & \cmask{} & \cnone{} & \crep{} & \cmask{} & $Q^*$ \\
\midrule
1    & 0.000 & 0.000 & 0.000 & 0.000 & 0.000 & 0.000 & 0.000 \\
32   & 0.000 & 1.238 & 0.000 & 0.000 & 0.158 & 0.001 & 0.099 \\
1024 & 0.000 & 1.433 & 0.000 & 0.001 & 0.098 & 0.001 & 0.062 \\
\bottomrule
\end{tabular}
\end{table}

\section{Training Limit}
\label{app:budget}

\Cref{tab:budget} compares three checkpoints on the reduced BLiMP set of 13,400 pairs that the BabyLM pipeline uses for fast evaluation.
The 9,000-step checkpoint is scored on this set only.
For the minimum-loss and final checkpoints we restrict the full predictions to the same pairs.
On this set, 5,227 pairs are frequency-adverse and 6,359 frequency-favorable.
Three pairs in the reduced set have identical grammatical and ungrammatical sentences.
They count as correct for every model, so they do not change any difference between conditions.

\begin{table}[h]
\caption{\textbf{Three checkpoints on the reduced BLiMP set}, \crep{} against \cnone{} and \cmark{} against \crep{}. Values are per seed pair in BLiMP points, and $I$ is as in \cref{tab:main}, with a 95\% interval.}
\label{tab:budget}
\centering\small
\begin{tabular}{llrrr}
\toprule
Checkpoint & Size & \crep{} $-$ \cnone{} & $I$ & \cmark{} $-$ \crep{} \\
\midrule
Minimum loss & 97M  & $-1.78$, $-3.37$, $-0.97$ & $-2.1$ $[-3.2, -1.0]$ & $-0.09$, $+3.91$, $+1.60$ \\
             & 287M & $-0.79$, $+0.99$, $-0.29$ & $-0.9$ $[-1.9, 0.2]$ & $+1.87$, $+1.01$, $+0.51$ \\
             & 935M & $-4.93$, $-0.11$, $-2.53$ & $-5.4$ $[-6.5, -4.3]$ & $+2.53$, $+1.36$, $+4.43$ \\
Step 9,000   & 97M  & $-1.82$, $-1.40$, $-0.47$ & $-7.3$ $[-8.4, -6.1]$ & $+1.46$, $+2.32$, $+2.04$ \\
             & 287M & $-1.91$, $-2.71$, $-0.82$ & $-12.3$ $[-13.5, -11.1]$ & $+0.86$, $+1.60$, $+1.81$ \\
             & 935M & $-1.69$, $-1.49$, $-4.01$ & $-10.1$ $[-11.3, -8.9]$ & $+2.59$, $+1.06$, $+2.07$ \\
Final        & 97M  & $-3.78$, $-1.96$, $-3.14$ & $-8.6$ $[-9.8, -7.4]$ & $+3.66$, $+2.93$, $+3.16$ \\
             & 287M & $-1.44$, $-2.19$, $-0.85$ & $-11.6$ $[-12.8, -10.3]$ & $+2.50$, $+3.58$, $+2.35$ \\
             & 935M & $-1.31$, $-3.22$, $-1.83$ & $-10.6$ $[-11.9, -9.3]$ & $+2.22$, $+1.90$, $+1.14$ \\
\bottomrule
\end{tabular}
\end{table}

The minimum-loss comparison of \cref{sec:phenomenon} pairs checkpoints from different points of training, \cref{tab:minloss}.
\cnone{} reaches its minimum loss at 2,700 to 3,900 steps, and replacement at 4,500 to 9,600 steps.
Early in training, the accuracy of every model on frequency-adverse pairs rises. From step 1,800 to step 5,400, the accuracy of \cnone{} on these pairs rises from 38--42\% to 52--55\%.
The minimum-loss checkpoint of replacement is therefore compared with a \cnone{} checkpoint that is still early in this rise.

\begin{table*}[t]
\caption{\textbf{Minimum-loss checkpoint, mean of three seeds.} Loss reduction uses the minimum validation loss of each run. $\Delta$BLiMP is the BLiMP change from \cnone{} in points. $I$ is the frequency interaction of \crep{} against \cnone{}.}
\label{tab:minloss}
\centering
\small
\begin{tabular}{lrrrrrrr}
\toprule
 & \multicolumn{3}{c}{Loss reduction} & \multicolumn{3}{c}{$\Delta$BLiMP} & $I$ \\
\cmidrule(lr){2-4}\cmidrule(lr){5-7}\cmidrule(lr){8-8}
Size & \crep{} & \cmask{} & \cmark{} & \crep{} & \cmask{} & \cmark{} & \crep{} \\
\midrule
97M  & 0.034 & 0.056 & 0.062 & $-1.97$ & $-0.64$ & $+0.01$ & $-1.7$ \\
287M & 0.021 & 0.069 & 0.058 & $-0.12$ & $+0.65$ & $+0.88$ & $-0.1$ \\
935M & 0.005 & 0.075 & 0.061 & $-2.46$ & $+0.12$ & $+0.23$ & $-4.6$ \\
\bottomrule
\end{tabular}
\end{table*}

\section{Diffusion Language Models}
\label{app:diffusion}

Discrete diffusion language models are trained to restore corrupted text, either from masked tokens or from random tokens.
We ask whether a diffusion model trained to restore random tokens also errs toward frequent tokens.
We corrupt 5\%, 15\% or 50\% of the tokens of WikiText-103 test windows of 1,024 tokens \citep{merity2017wikitext}, the context length the models were trained on, and read each model's prediction at the corrupted positions.
For Duo, the model trained with random tokens, we remove the probability of the observed random token before reading the prediction.
The wrong predictions of Duo are more frequent than those of the masked models MDLM and SEDD \citep{sahoo2024mdlm,lou2024sedd} at corruption rates 0.05, 0.15 and 0.5.
On short BLiMP sentences the sign is opposite.
Masked and random-token diffusion models also differ in objective and training schedule, so this comparison is a check of direction only.

\paragraph{Models.}
We use the released checkpoints of the Duo repository \citep{sahoo2025duo}, which share the GPT-2 tokenizer, a 12-layer Transformer with hidden size 768, OpenWebText \citep{gokaslan2019openwebtext} and about one million training steps.
The autoregressive model scores a sentence exactly.
The diffusion models score a sentence by the evidence lower bound of the Duo repository, with exponential moving-average weights.
The two sentences of a minimal pair share the same random time steps and corruption draws.

\paragraph{BLiMP.}
We score the filtered BLiMP pairs and choose the sentence with the lower negative log-likelihood or bound.
With 2,048 time steps averaged over two seeds, the two seeds choose the same sentence in 95.3\% of pairs for MDLM, 95.5\% for SEDD and 91.0\% for Duo.
BLiMP is 81.9 for the autoregressive model, 76.7 for MDLM, 78.8 for SEDD and 69.7 for Duo.
The frequency interaction of Duo against MDLM is $+11.2$ points, $[10.5, 12.0]$, opposite in sign to the interaction of \crep{} against \cmask{} in our models.
Grouping pairs by OpenWebText unigram frequency instead of BabyLM frequency gives $+7.9$ points.
On these short sentences the bound of Duo is loose, 26.9 nats per token against 9.5 for MDLM and 6.7 for the autoregressive model. On 1,024-token windows of WikiText-103, the three models are within 0.15 nats of each other.

\paragraph{Restoration probe.}
\Cref{tab:diffusion} reports this restoration probe on WikiText-103 windows and on the grammatical BLiMP sentences.
$\phi$ is the mean difference in OpenWebText unigram log-probability between the wrong top-1 prediction and the correct token, so a larger $\phi$ means wrong predictions that are more frequent.
On BLiMP sentences Duo has the smallest $\phi$, and the expected unigram log-probability of its prediction falls below that of the correct token, so its predictions tend toward rare tokens.
The BLiMP interaction of Duo is thus consistent with its behavior on short inputs, and not with the direction it shows in the setting it was trained for.

\begin{table}[h]
\caption{\textbf{Restoration probe.} Accuracy is top-1 accuracy at corrupted positions and $\phi$ is defined in the text, in nats. $\Phi$ is $\phi$ of Duo minus $\phi$ of MDLM with a 95\% interval over windows or sentences.}
\label{tab:diffusion}
\centering\small
\begin{tabular}{llrrrrrrr}
\toprule
 & & \multicolumn{3}{c}{Accuracy} & \multicolumn{3}{c}{$\phi$} & \\
\cmidrule(lr){3-5}\cmidrule(lr){6-8}
Input & Rate & MDLM & SEDD & Duo & MDLM & SEDD & Duo & $\Phi$ \\
\midrule
WikiText-103 & 0.05 & 0.707 & 0.695 & 0.688 & 0.71 & 0.77 & 0.86 & $+0.15$ $[0.07, 0.22]$ \\
             & 0.15 & 0.668 & 0.658 & 0.648 & 0.81 & 0.86 & 0.95 & $+0.14$ $[0.10, 0.19]$ \\
             & 0.5  & 0.447 & 0.444 & 0.405 & 1.44 & 1.50 & 1.66 & $+0.22$ $[0.20, 0.25]$ \\
BLiMP        & 0.05 & 0.236 & 0.245 & 0.202 & 1.53 & 1.96 & 1.08 & $-0.44$ $[-0.49, -0.39]$ \\
             & 0.15 & 0.205 & 0.216 & 0.168 & 1.65 & 2.09 & 0.95 & $-0.70$ $[-0.73, -0.68]$ \\
             & 0.5  & 0.111 & 0.117 & 0.072 & 2.14 & 2.86 & 0.54 & $-1.59$ $[-1.61, -1.57]$ \\
\bottomrule
\end{tabular}
\end{table}

\end{document}